\documentclass[10pt,twocolumn,letterpaper]{article}

\usepackage[pagenumbers]{cvpr} 

\definecolor{cvprblue}{rgb}{0.21,0.49,0.74}
\usepackage[pagebackref,breaklinks,colorlinks,allcolors=cvprblue]{hyperref}
\usepackage{amsmath,amssymb}
\usepackage{multirow}

\usepackage{overpic}
\def\confName{CVPR}
\def\confYear{2027}

\title{Mitigating Numerical Hallucinations in LVLMs via Counting-Sensitive Visual
Enhancement}

\author{
Yaying Chen\textsuperscript{1,2*}, 
Kelu Yao\textsuperscript{2*}, 
Zhenxin Qin\textsuperscript{3}, 
Junxiao Xue\textsuperscript{1,2}, 
Chenghui Lv\textsuperscript{1,2}, 
Yekai Huang\textsuperscript{1,2}, \\
Xiangyang Miao\textsuperscript{1,2}, 
Shanji Liu\textsuperscript{1,2}, 
Wen Shen\textsuperscript{3$\dagger$}, 
Chao Li\textsuperscript{2$\dagger$}
\\
{\small \textsuperscript{1}Zhejiang University, Hangzhou \quad
\textsuperscript{2}Zhejiang Lab, Hangzhou \quad}
{\small \textsuperscript{3}Tongji University, Shanghai}\\
{\small China}
\\
{\small \textsuperscript{*}Equal contribution. \quad \textsuperscript{$\dagger$}Corresponding authors.}
}

\begin{document}
\maketitle
\begin{abstract}
Large Vision-Language Models (LVLMs) rely on visual counting across many vision-language tasks, such as chart understanding, geometric reasoning, and multi-step visual reasoning. However, LVLMs still suffer from numerical hallucinations, generating quantities that are inconsistent with the visual input. Existing studies have primarily focused on mitigating object hallucinations, but they cannot effectively address the more complex numerical hallucinations that require quantity aggregation beyond object recognition. In this work, our attention analysis suggests that visual counting is not reducible to object recognition, but requires quantity aggregation from count-relevant visual evidence in middle-to-late layers. Motivated by this finding, we propose a training-free framework that identifies count-relevant image regions and enhances the LVLM's attention toward them. Specifically, we define the Counting-Relevant Sensitive (CRS) score with SAM-derived instance masks to identify attention heads most sensitive to counting cues, thereby localizing key counting evidence. We further introduce Counting-Sensitive Visual Enhancement (CSVE) to enhance the LVLM's attention to these regions during inference. Experiments across counting benchmarks and LVLM architectures show that CSVE can improve counting accuracy without additional training.
\end{abstract}    
\section{Introduction}
Large Vision-Language Models (LVLMs) rely on visual counting across many vision-language tasks, such as visual question answering (VQA), chart understanding, and complex multimodal reasoning \citep{Liu_2024_CVPR,dai2023instructblip,chen2024internvl,bai2025qwen3vltechnicalreport}. However, LVLMs remain vulnerable to numerical hallucinations in visual counting, where they output plausible but incorrect quantities that are not fully supported by visual evidence \citep{acharya2019tallyqa}. This problem therefore reduces the reliability of LVLMs in applications that require accurate quantities.

\begin{figure}[t]
\centering
\includegraphics[width=\columnwidth]{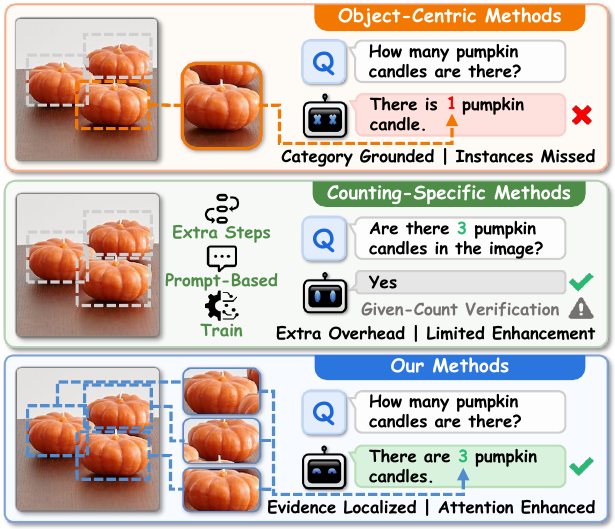} 
\caption{Comparison of methods for numerical hallucination. Object-centric methods ground the category but may miss count-relevant instances for quantity aggregation. Counting-specific methods emphasize given-count verification, add overhead and provide limited visual enhancement for direct numerical answering. Our method localizes count-relevant evidence and enhances attention at inference.}
\label{fig:numerical_hallucination}
\end{figure}

Existing hallucination mitigation studies have primarily focused on object hallucinations, using either training-based visual grounding \citep{wu2025ecmPO, xie2024vdpo} or training-free inference adjustment \citep{leng2024vcd,wang2024icd,chen2024halc}. Only a few works study numerical hallucination and visual counting, mainly through consistency-based mitigation \citep{zhang2024quantity}, divide-and-conquer counting \citep{qharabagh2024lvlmcount}, or PIH analysis \citep{rudman2026promptinduced}. As illustrated in Figure~\ref{fig:numerical_hallucination}, object-centric methods are not tailored to the multi-instance aggregation required by numerical hallucination, while counting-specific methods emphasize given-count verification, introduce substantial overhead and provide limited visual enhancement for direct numerical answering. This motivates a training-free approach that directly localizes and enhances count-relevant visual evidence during inference.

We therefore first investigate how LVLMs allocate visual attention when producing quantities. We observe that count-relevant tokens rely more on later-layer visual attention than object noun tokens, while only a small subset of attention heads consistently focuses on count-relevant regions. Inspired by this observation, we propose to enhance the LVLM's attention to these regions during inference. Specifically, we first identify counting-sensitive attention heads from token-specific attention statistics, then use them to localize key counting regions and enhance visual attention toward these regions without additional training.


To locate count-relevant image regions, we define the Counting-Relevant Sensitive (CRS) score to measure the sensitivity of each attention head to count-relevant visual evidence. Visualization results suggest that attention heads with high CRS scores tend to focus on count-relevant visual instances, supporting the use of CRS scores for head selection. We also find that high-CRS heads mainly emerge in the middle-to-late layers, suggesting that these layers are more sensitive to count-relevant visual evidence.

Therefore, we propose the Counting-Sensitive Visual Enhancement (CSVE) method to enhance the attention of selected layers toward count-relevant image regions, mitigating numerical hallucinations. Specifically, in each selected layer, we derive an enhancement mask from attention heads with high CRS scores to identify image regions that contain key counting evidence. We also use low-CRS heads to form an optional denoising mask for suppressing visually dominant but less count-relevant regions. Finally, we use the resulting mask to modulate the attention maps of all heads within the selected layer, enhancing their focus on count-relevant regions.

Our main contributions are as follows:
\begin{itemize}
    \item We introduce a CRS score to quantify how strongly each attention head attends to count-relevant object instances. Leveraging this score, we identify high-CRS heads and reveal that count-relevant sensitivity differs from object noun sensitivity and emerges in later layers.
    \item We present the training-free CSVE method to enhance attention toward count-relevant regions while reducing interference from less count-relevant regions.
    \item Experiments on counting benchmarks with multiple LVLM architectures show that our method can improve counting accuracy without additional training.
\end{itemize}

\begin{figure}[t]
\centering
\includegraphics[width=\linewidth]{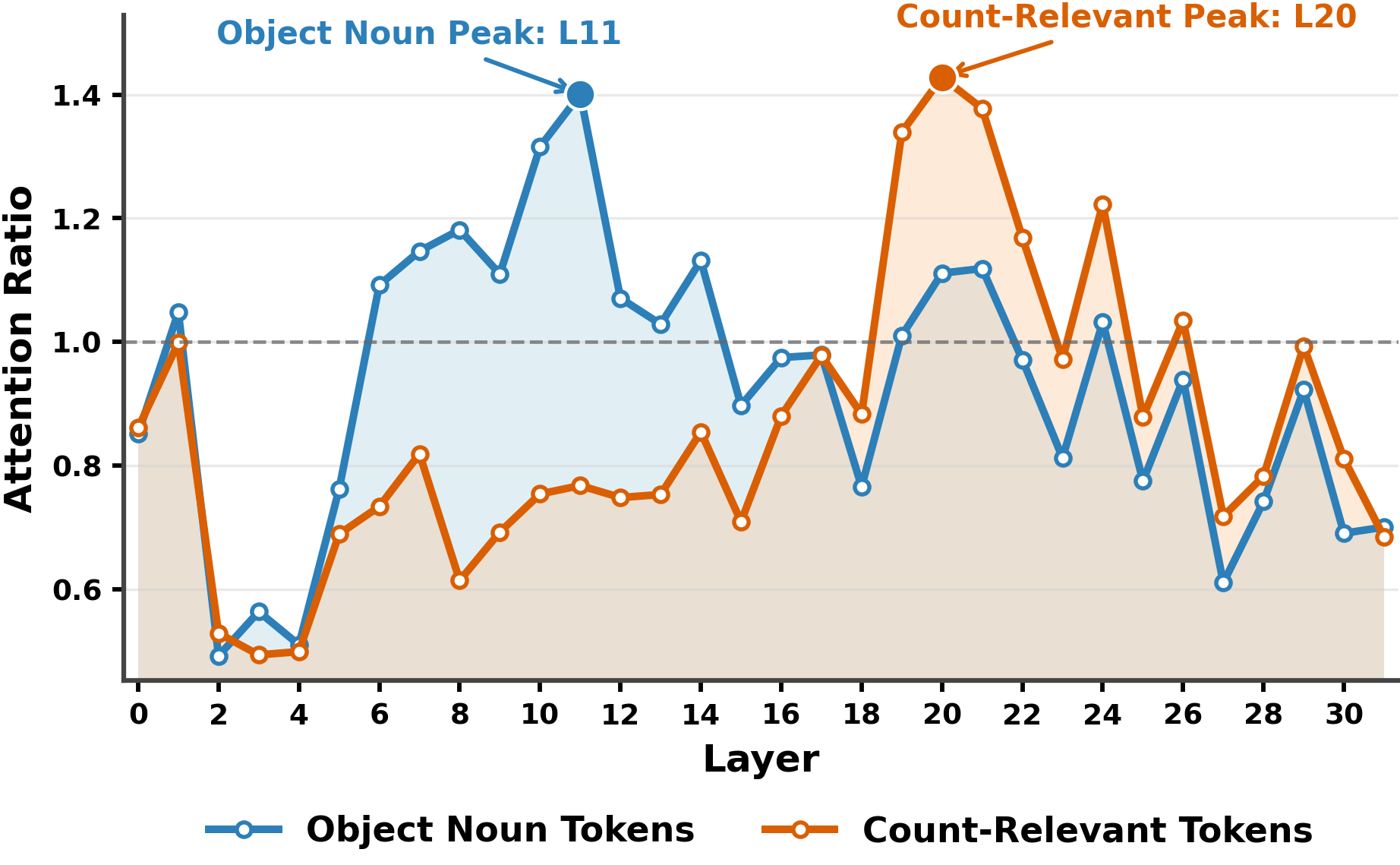}
\caption{Layer-wise distributions of attention ratios for object noun and count-relevant tokens. Object noun tokens obtain higher ratios in earlier layers, while count-relevant tokens exceed the baseline in later layers.}
\label{fig:layerwise_token_attention_ratio}
\end{figure}
\section{Related Work}
\noindent\textbf{Large Vision-Language Models.}
Recent LVLMs have become a common interface for open-ended multimodal understanding \citep{chen2024sharegpt4v,chen2024internvl}. These models typically connect a visual encoder with a pretrained LLM through a lightweight alignment module, with representative designs including MLP projectors in LLaVA-1.5 \citep{Liu_2024_CVPR}, Q-Former queries in InstructBLIP \citep{dai2023instructblip}, and an enhanced vision-language alignment pipeline in InternVL \citep{chen2024internvl}. Despite their capabilities, these LVLMs still suffer from numerical hallucinations and counting errors, limiting their reliability in counting-related tasks.

\noindent\textbf{Counting and Hallucination in LVLMs.}
Numerical hallucination occurs when generated numbers conflict with visual evidence \citep{acharya2019tallyqa,zhang2024quantity,nguyen2025pairtally}. Generic methods like VCD \citep{leng2024vcd} and ICD \citep{wang2024icd} target object hallucinations and are not tailored to multi-instance counting \citep{chen2024halc,jiang2025attentionlens}. Only a few counting-specific studies, such as Quantity Matters \citep{zhang2024quantity}, LVLM-COUNT \citep{qharabagh2024lvlmcount}, and PIH analysis \citep{rudman2026promptinduced}, focus on given-count verification, query decomposition, or diagnostic prompts. However, they provide limited visual enhancement for direct numerical answering. Consequently, we propose a training-free method to enhance count-relevant visual evidence during inference.

\section{Background and Motivation}
\noindent\textbf{LVLM Input and Generation for Counting.}
Given an image $I=\{v_1,\ldots,v_{N_I}\}$ with $N_I$ image tokens and a counting question $Q=\{q_1,\ldots,q_{N_Q}\}$ with $N_Q$ text tokens, an LVLM first encodes the image into visual token embeddings through a vision encoder and a modality projector. We denote the resulting visual embeddings as $X_I\in\mathbb{R}^{N_I\times d}$, where $d$ is the hidden dimension. The counting question is tokenized and mapped into textual embeddings $X_Q\in\mathbb{R}^{N_Q\times d}$. The LLM backbone then takes the concatenated multimodal sequence $X=[X_I:X_Q]$ as input and predicts the next token based on the current generation prefix:
\begin{equation}
    p(y_{\mathrm{next}} \mid X, y_{\mathrm{prev}})
    = f_{\theta}(X, y_{\mathrm{prev}}),
\end{equation}
where $y_{\mathrm{next}}$ denotes the next token to be generated, $y_{\mathrm{prev}}$ denotes the previously generated token sequence, and $f_{\theta}$ denotes the LVLM parameterized by $\theta$.
For counting questions, the model must not only recognize the queried object category but also associate count-relevant tokens in $Q$ with all corresponding visual instances in $I$.

\noindent\textbf{Visual Attention in LVLMs.}
Visual attention in LVLMs can be represented by the softmax attention from a text token to image tokens, indicating which visual regions the language model relies on when producing an answer \citep{bi2025unveiling,kang2025fewheads}. Prior work shows that such internal attention maps can reflect image regions relevant to visual questions \citep{zhang2025mllmsknow}. Given the image-question pair $(I,Q)$, for the $l$-th layer and the $h$-th attention head, we denote the text-to-image attention of a question token $q$ as $A^{(l,h)}_{q}\in\mathbb{R}^{1\times N_I}$, where $l\in\{1,\ldots,L\}$ and $h\in\{1,\ldots,H\}$. This vector contains the attention weights assigned by the question token to all image tokens.

\noindent\textbf{Motivation.}
To investigate attention behavior in numerical hallucinations, we analyze the attention patterns of LLaVA-1.5-7B when answering counting questions, focusing on whether count-relevant tokens and object noun tokens attend to count-relevant image regions at the same layers.

Given an image-question pair $(I,Q)$ and its corresponding instance mask set $\mathcal{M}=\{m_i\}_{i=1}^{N_m}$, for a question token $q$, we first average the attention maps of all heads in the $l$-th layer:
\begin{equation}
    A^{(l)}_{q}
    =
    \frac{1}{H}\sum_{h=1}^{H} A^{(l,h)}_{q}.
\end{equation}
Based on the layer-averaged attention map $A^{(l)}_{q}$, we compute the layer-wise attention ratio by averaging instance masks:
\begin{equation}
    r^{(l)}_{q}
    =
    \frac{1}{N_m}\sum_{i=1}^{N_m}
    \frac{a_i^{(l)}}
    {\frac{|\Omega_i|}{N_I}\sum_{j=1}^{N_I} A^{(l)}_{q,j}+\epsilon},
\end{equation}
where $a_i^{(l)}$ is the total attention of $A^{(l)}_{q}$ within the $i$-th instance mask, $\Omega_i$ is the set of image-token indices covered by this mask, and $\epsilon$ is a small constant for numerical stability. The denominator gives the expected attention of an area-matched region under the global image-token attention distribution.
Thus, $r^{(l)}_{q}>1$ indicates extra attention to the target regions compared with the area-normalized baseline. For each token group, we average $r^{(l)}_{q}$ over all tokens in the group to obtain its layer-wise attention distribution.

As shown in Figure~\ref{fig:layerwise_token_attention_ratio}, object noun tokens and count-relevant tokens show different layer-wise distributions of attention ratios. Object noun tokens obtain higher ratios in earlier layers, whereas count-relevant tokens exceed the baseline more clearly in later layers. This suggests that \textbf{object noun tokens and count-relevant tokens rely on visual attention at different layers}.

\begin{figure}[t]
\centering
\includegraphics[width=\linewidth]{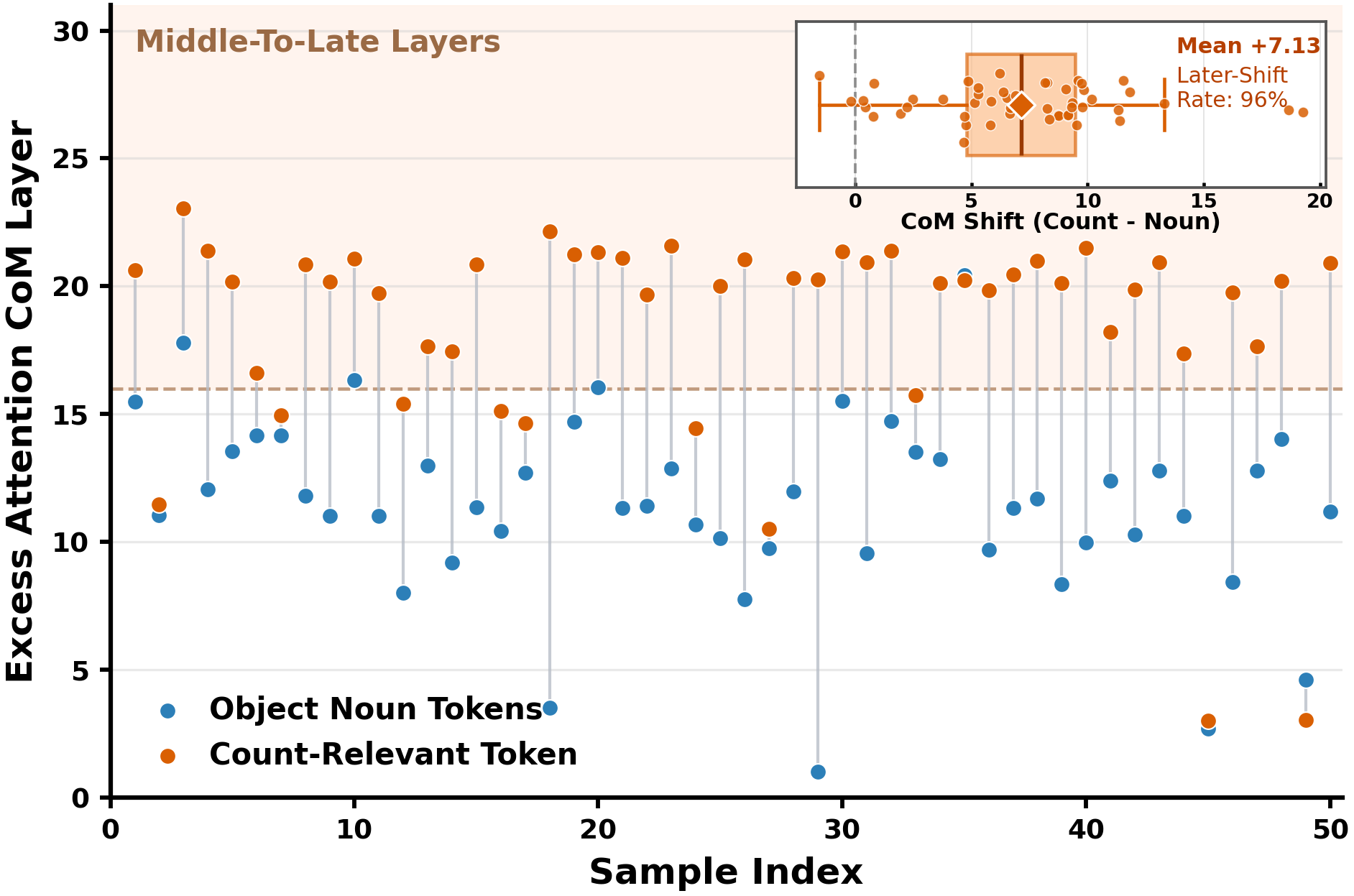}
\caption{Excess-attention CoM shift between object noun and count-relevant tokens. The mean CoM shift reaches $+7.13$ layers, and $96\%$ of samples show positive shifts, indicating that count-relevant tokens concentrate excess attention more in later layers than object noun tokens.}
\label{fig:com_shift}
\end{figure}

To quantify this layer-wise shift, we compute the excess-attention center of mass (CoM) over 50 samples. For token group $g\in\{\mathrm{noun},\mathrm{count}\}$, let $\bar{r}^{(l)}_{g}$ be its average attention ratio at layer $l$. Since $r=1$ is the area-normalized baseline, we compute CoM from above-baseline attention:
\begin{equation}
    c_g=
    \frac{\sum_{l=1}^{L} l\cdot \max(\bar{r}^{(l)}_{g}-1,0)}
    {\sum_{l=1}^{L} \max(\bar{r}^{(l)}_{g}-1,0)},
\end{equation}
where $L$ is the number of layers. We measure the CoM shift as:
\begin{equation}
    \Delta_{\mathrm{CoM}}=c_{\mathrm{count}}-c_{\mathrm{noun}}.
\end{equation}
A positive $\Delta_{\mathrm{CoM}}$ means that count-token excess attention is concentrated later than noun-token attention. Figure~\ref{fig:com_shift} shows this positive shift in most samples, indicating that \textbf{the model allocates stronger later-layer attention for count-relevant tokens than for object noun tokens}.

\begin{figure*}[t]
\centering
\includegraphics[width=\textwidth]{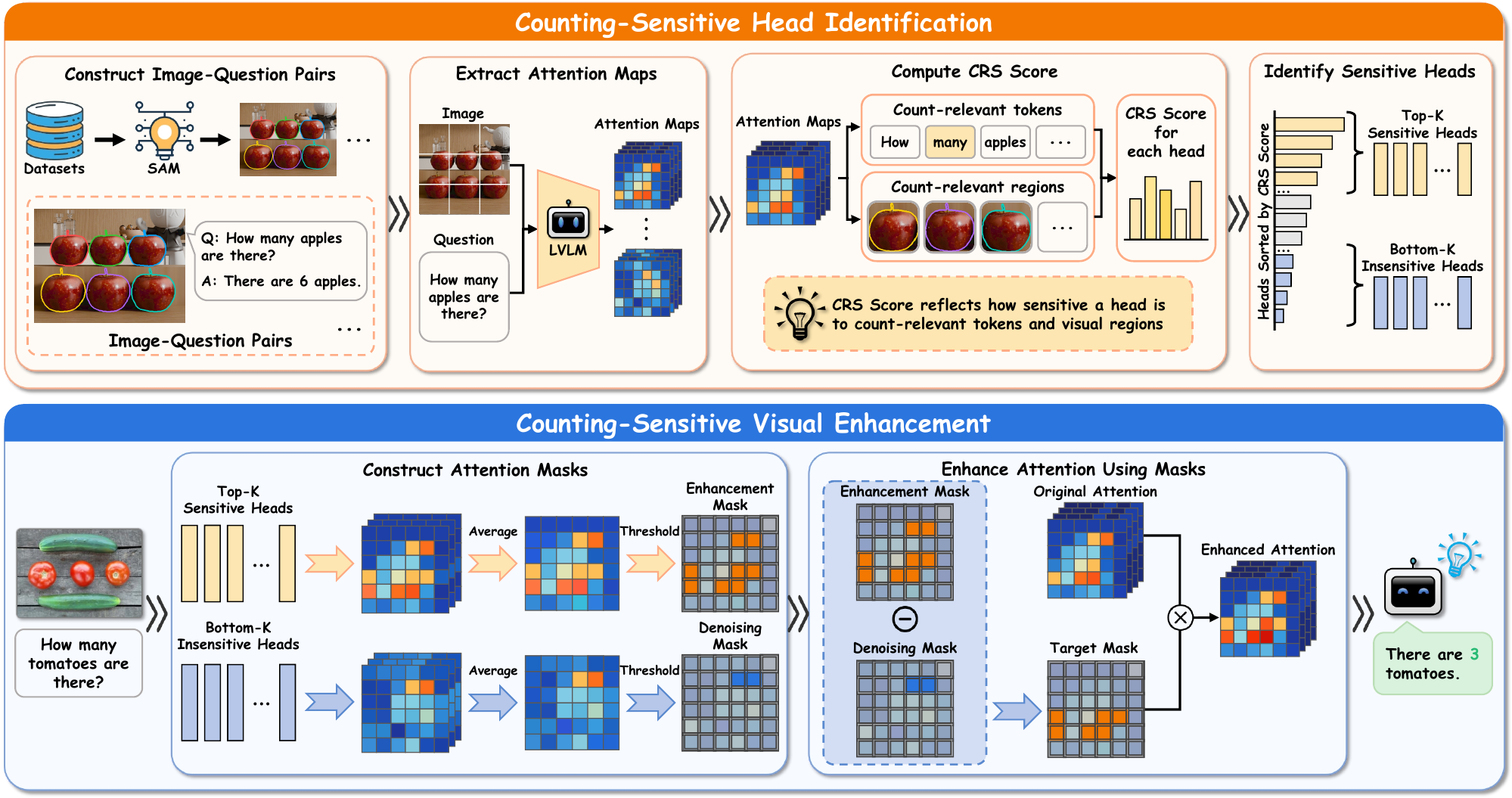}
\caption{Overview of the proposed framework, consisting of two core components: Counting-Sensitive Head Identification, which calculates Counting-Relevant Sensitive (CRS) scores to identify counting-sensitive heads; and Counting-Sensitive Visual Enhancement, which uses these heads to enhance attention toward count-relevant regions during inference.}
\label{fig:method_framework}
\end{figure*}

\begin{figure}[t]
    \centering
    \includegraphics[width=\linewidth]{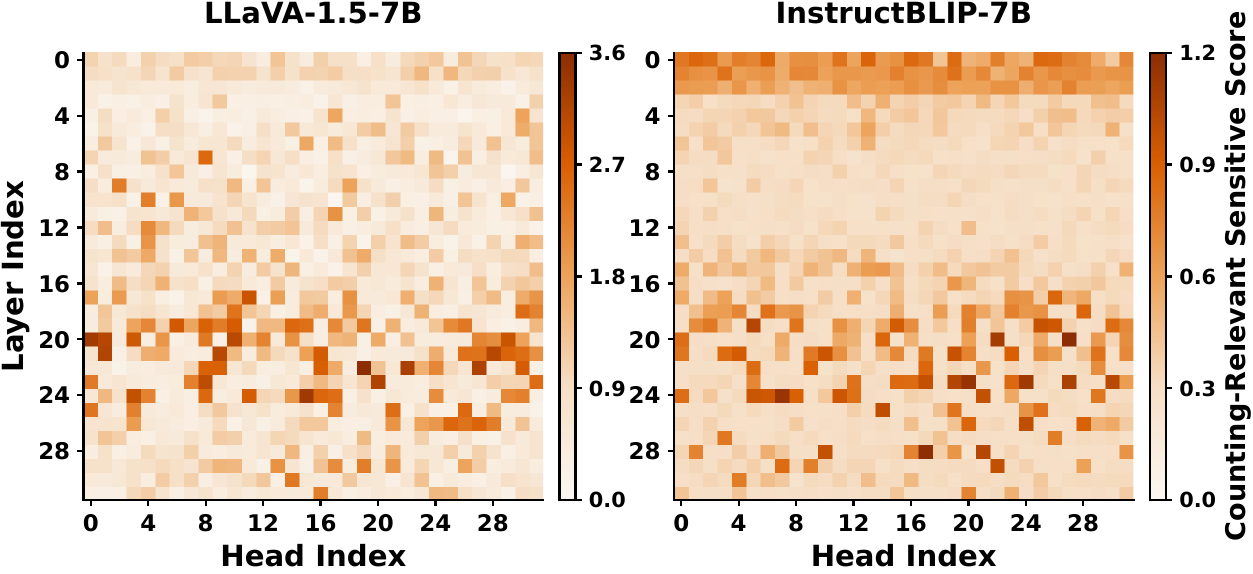}
    \caption{Layer-head distributions of CRS scores. CRS scores for the count-relevant token show a sparse layer-wise pattern, where middle-to-late layers exhibit higher sensitivity to count-relevant visual evidence.}
    \label{fig:crs_heatmap}
\end{figure}

Based on these observations, we identify a mismatch between object grounding and quantity aggregation in the model's attention behavior. The layer-wise attention ratio and CoM shift results show that LVLMs can ground object nouns in earlier layers, but count-relevant tokens rely more on later-layer attention to cover target instances. This suggests that faithful counting requires strengthening later-layer visual evidence used for quantity aggregation, rather than relying only on object grounding. Therefore, we posit that \textbf{mitigating numerical hallucinations requires enhancing the LVLM's attention toward count-relevant visual evidence in counting-sensitive layers}. For instance, as illustrated in Figure~\ref{fig:numerical_hallucination}, the model must cover target pumpkin instances and aggregate them into the quantity concept of ``3'', rather than focusing on a single pumpkin candle. To achieve this, we confront two key challenges:

\noindent\textbf{Challenge 1: How to Identify Counting-Relevant Image Regions?}
Prior research has shown that attention heads in LLMs can serve different functions, with a small subset specializing in retrieving task-relevant information from the input context \citep{elhelo2024maps,xiao2024duoattention}. Motivated by this functional specialization, we aim to identify attention heads that are sensitive to counting. Based on these heads, we identify the highly activated regions and select them as counting-relevant image regions.

\noindent\textbf{Challenge 2: How to Guide the LVLM's Focus toward Counting-Relevant Image Regions?}
Recent diagnostic studies reveal that LVLMs may still underuse visual evidence or produce hallucinated answers even when the required information is present in the image \citep{tong2024eyes,guan2024hallusionbench}. Nevertheless, numerical hallucinations require a more fine-grained intervention: simply strengthening generic visual attention may still fail to cover all instances needed for faithful counting. We therefore enhance attention toward the counting-relevant regions identified by high-CRS heads, with an optional low-CRS denoising signal to reduce over-enhancement on less count-relevant regions. This enables the model to focus more on visual evidence required for quantity aggregation without additional training.
\section{Method}
\label{sec:method}
To address the challenges, we introduce a training-free framework for mitigating numerical hallucinations in LVLMs. Figure~\ref{fig:method_framework} gives an overview of our framework, which includes two components: counting-sensitive head identification and counting-sensitive visual enhancement.

\subsection{Counting-Sensitive Head Identification}

\noindent\textbf{Computing CRS Scores from Count-Relevant Attention.}
To identify attention heads that are sensitive to count-relevant visual evidence, we compute CRS scores on an offline calibration set and use the resulting ranking to select counting-sensitive heads. Specifically, given an image-question pair $(I,Q)$, we identify the count-relevant objects queried by $Q$ and annotate their instance masks using SAM \citep{kirillov2023segment}. For example, as shown in Figure~\ref{fig:method_framework}, given the question ``How many apples are there?'', we annotate each apple instance with a mask. More samples and annotation details are provided in Section~A of the supplementary material.

\begin{figure}[t]
    \centering
    \includegraphics[width=\linewidth]{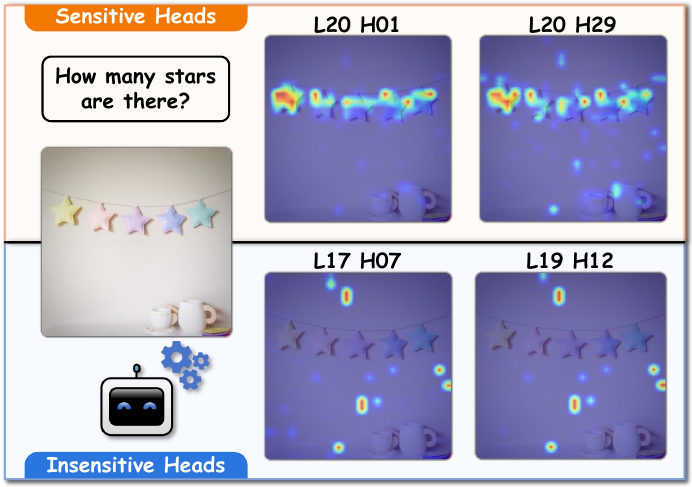}
    \caption{Attention visualization of CRS-selected heads. On the same LLaVA-1.5-7B sample, high-CRS heads focus on count-relevant instances, whereas low-CRS heads respond to background or less count-relevant regions.}
    \label{fig:crs_head_comparison}
\end{figure}

To evaluate attention-head sensitivity to count-relevant visual evidence, we propose a metric to quantify attention concentration on count-relevant image regions, termed the Counting-Relevant Sensitive (CRS) score. Given the count-relevant token $c$, let $w^{(l,h)}_{j}$ denote the attention weight assigned by $c$ to the $j$-th image token. For the $i$-th instance mask $m_i$, let $\Omega_i$ denote image-token indices covered by this mask. We define the total attention within $m_i$ as:
\begin{equation}
    a_i^{(l,h)}
    =
    \sum_{j\in\Omega_i} w^{(l,h)}_{j}.
\end{equation}
We normalize this value by the expected attention of an area-matched region under the global image-token attention distribution. The attention ratio on $m_i$ is defined as:
\begin{equation}
    r^{(l,h)}_{i}
    =
    \frac{a_i^{(l,h)}}
    {\frac{|\Omega_i|}{N_I}\sum_{j=1}^{N_I} w^{(l,h)}_{j}+\epsilon},
\end{equation}
where $\epsilon$ is used for numerical stability. The CRS score for the $h$-th head in the $l$-th layer is then defined by averaging this attention ratio over all calibration samples and instance masks:
\begin{equation}
    \mathrm{CRS}^{(l,h)}
    =
    \frac{1}{|\mathcal{D}|}
    \sum_{(I,Q)\in\mathcal{D}}
    \frac{1}{N_m}\sum_{i=1}^{N_m} r^{(l,h)}_{i},
\end{equation}
where $\mathcal{D}$ denotes the calibration set used for CRS estimation.

\begin{figure}[t]
    \centering
    
    \begin{minipage}{0.48\linewidth}
        \centering
        \begin{overpic}[width=\linewidth]{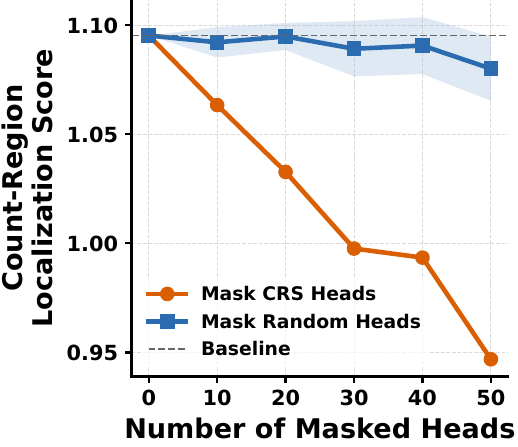}
          \put(-1,99){\makebox(0,0)[lt]{\textbf{(a)}}}
        \end{overpic}
    \end{minipage}
    \hfill
    \begin{minipage}{0.48\linewidth}
        \centering
        \begin{overpic}[width=\linewidth]{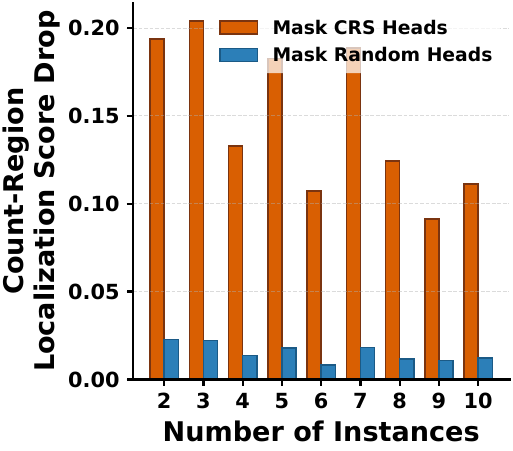}
          \put(-1,99){\makebox(0,0)[lt]{\textbf{(b)}}}
        \end{overpic}
    \end{minipage}
    \caption{(a) Count-region localization scores under different numbers of masked heads. (b) Localization-score drops across different instance counts.}
    \label{fig:crs_masking_localization}
\end{figure}

A higher CRS score indicates that the corresponding head allocates stronger attention to count-relevant image regions than the area-normalized baseline, suggesting that it is more sensitive to count-relevant visual evidence. Figure~\ref{fig:crs_heatmap} visualizes the distribution of CRS scores across all layers and attention heads. The results show a sparse layer-wise pattern: only a subset of attention heads exhibits high CRS scores, with high-response heads appearing more frequently in middle-to-late layers, whereas shallow layers display lower CRS scores. This indicates that \textbf{counting sensitivity is not uniformly distributed across the network and is concentrated in middle-to-late layers, where count-relevant tokens more consistently capture counting cues for quantity aggregation.} We therefore rank all heads by their CRS scores and select high-CRS heads as counting-sensitive heads, while low-CRS heads are treated as counting-insensitive heads.

\noindent\textbf{Validating CRS Scores for Head Selection.}
In the previous analysis, we visualize the layer-head distribution of CRS scores in Figure~\ref{fig:crs_heatmap}. To further examine whether these scores reflect meaningful head behavior, Figure~\ref{fig:crs_head_comparison} shows that \textbf{high-CRS heads focus on count-relevant object instances, whereas low-CRS heads mainly activate on background patterns or other less count-relevant regions.} We also conduct a head-masking validation on held-out counting samples in Figure~\ref{fig:crs_masking_localization}. Count-region localization is measured by the attention concentration on SAM-derived masks of count-relevant object instances, and the localization-score drop is computed relative to the unmasked baseline after masking each head group. Compared with masking random heads of the same size, masking high-CRS heads produces a larger localization drop. This suggests that \textbf{high-CRS heads are functionally involved in localizing counting evidence across samples, rather than reflecting generic or sample-specific attention patterns.} Therefore, in the subsequent visual enhancement stage, we use high-CRS heads to localize key counting evidence and treat low-CRS heads only as an optional denoising signal.

\begin{figure}[t]
    \centering
    \includegraphics[width=\linewidth]{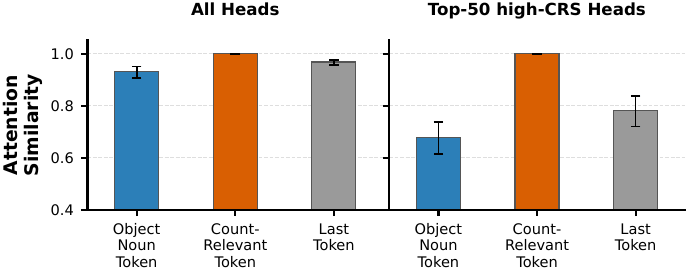}
  \caption{\textbf{Attention similarity of different query positions.} The count-relevant token is stable across pairs, whereas attention at the noun and last-token positions varies among the top-50 high-CRS heads, indicating target-conditioned adaptation at later positions.}
    \label{fig:causal_token_attention_consistency}
\end{figure}

We further investigate the mechanism of counting-sensitive heads by varying only ``\textless Noun\textgreater{}'' in same-image pairs following the template ``How many \textless Noun\textgreater{} are there?''. Figure~\ref{fig:causal_token_attention_consistency} shows that ``many'' maintains nearly identical attention maps, whereas the target noun and question-last token exhibit substantially lower similarity, especially within the top-50 high-CRS heads. This pattern reveals a division of roles: the count-relevant token provides a stable visual reference, while later query positions adapt their attention to the target object. Since the count-relevant token remains stable across target-object substitutions, we use it as the offline anchor for CRS calibration.

\begin{table*}[t]
\centering
\small
\renewcommand{\arraystretch}{1.05}
\setlength{\tabcolsep}{5.5pt}
\begin{tabular}{@{\hspace{1.5pt}}l@{\hspace{1.5pt}}|l|cc|cc|cc|cc}
\hline\hline
\multirow[c]{2}{*}{\textbf{Benchmark}} & \multirow[c]{2}{*}{\textbf{Method}} & \multicolumn{2}{c|}{\textbf{LLaVA-1.5-7B}} & \multicolumn{2}{c|}{\textbf{InstructBLIP-7B}} & \multicolumn{2}{c|}{\textbf{InternVL2.5-8B}} & \multicolumn{2}{c}{\textbf{ShareGPT4V-7B}} \\
\cline{3-10}
 & & \textbf{Acc.} & \textbf{$\Delta$ CI} & \textbf{Acc.} & \textbf{$\Delta$ CI} & \textbf{Acc.} & \textbf{$\Delta$ CI} & \textbf{Acc.} & \textbf{$\Delta$ CI} \\
\hline
\multirow[c]{4}{*}{\textbf{TallyQA}} & Vanilla & 41.28 & -- & 58.99 & -- & 68.78 & -- & 56.90 & -- \\
 & + VCD & 40.20 & $[-1.56,-0.59]$ & 58.41 & $[-1.09,-0.06]$ & 66.96 & $[-2.14,-1.50]$ & 56.99 & $[-0.23,+0.41]$ \\
 & + ICD & 40.90 & $[-0.66,-0.10]$ & 52.52 & $[-6.81,-6.13]$ & 66.32 & $[-2.66,-2.28]$ & \textbf{58.58} & $[+1.33,+2.02]$ \\
 & \textbf{+ Ours} & \textbf{43.13} & $[+1.63,+2.06]$ & \textbf{59.67} & $[+0.53,+0.84]$ & \textbf{69.56} & $[+0.59,+0.96]$ & 58.02 & $[+0.83,+1.41]$ \\
\hline
\multirow[c]{4}{*}{\textbf{HowMany-QA}} & Vanilla & 40.11 & -- & 53.29 & -- & 55.82 & -- & 48.31 & -- \\
 & + VCD & 36.13 & $[-5.33,-2.60]$ & 48.67 & $[-6.13,-3.11]$ & 53.84 & $[-3.00,-0.96]$ & 47.78 & $[-1.47,+0.40]$ \\
 & + ICD & 41.04 & $[+0.22,+1.67]$ & 47.78 & $[-6.56,-4.49]$ & 54.09 & $[-2.31,-1.18]$ & 48.24 & $[-1.02,+0.87]$ \\
 & \textbf{+ Ours} & \textbf{40.80} & $[+0.11,+1.29]$ & \textbf{53.98} & $[+0.20,+1.20]$ & \textbf{56.80} & $[+0.42,+1.53]$ & \textbf{48.91} & $[-0.11,+1.31]$ \\
\hline
\multirow[c]{4}{*}{\textbf{VQAv2-counting}} & Vanilla & 39.20 & -- & 49.94 & -- & 53.21 & -- & 47.29 & -- \\
 & + VCD & 35.10 & $[-4.68,-3.50]$ & 45.26 & $[-5.33,-4.02]$ & 51.72 & $[-1.92,-1.05]$ & 46.30 & $[-1.40,-0.57]$ \\
 & + ICD & 39.18 & $[-0.36,+0.33]$ & 44.97 & $[-5.41,-4.51]$ & 51.42 & $[-2.03,-1.55]$ & 47.24 & $[-0.45,+0.34]$ \\
 & \textbf{+ Ours} & \textbf{39.98} & $[+0.53,+1.03]$ & \textbf{50.42} & $[+0.27,+0.68]$ & \textbf{53.86} & $[+0.42,+0.89]$ & \textbf{47.70} & $[+0.10,+0.72]$ \\
\hline\hline
\end{tabular}
\caption{Performance and reliability comparison of different methods on numerical hallucinations across TallyQA, HowMany-QA, and VQAv2-counting. More detailed results are provided in Section~E of the supplementary material.}
\label{tab:main_counting_results}
\end{table*}

\begin{table}[t]
\centering
\small
\renewcommand{\arraystretch}{1.05}
\begin{tabular*}{\columnwidth}{l|c|c|c}
\hline
\textbf{Method} & \textbf{HowMany} & \textbf{VQAv2-C} & \textbf{Calls/sample} \\
\hline
Vanilla & 40.11 & 39.20 & 1.000 \\
PIH & 38.89 & 38.69 & 1.000 \\
LVLM-COUNT$^{\dagger}$ & \textbf{44.89} & \textbf{43.40} & 3.645 \\
CSVE & 40.80 & 39.98 & 1.000 \\
\hline
\end{tabular*}
\caption{Performance and runtime-call comparison with counting-specific methods on LLaVA-1.5-7B.}
\label{tab:counting_specific_baselines}
\end{table}

\subsection{Counting-Sensitive Visual Enhancement}
After identifying counting-sensitive heads, we apply CSVE to amplify the LVLM's attention toward count-relevant image regions by modifying the pre-softmax attention scores during inference. As shown in Figure~\ref{fig:crs_head_comparison}, high-CRS heads mainly capture count-relevant instances (e.g., stars). However, they may also respond to less count-relevant regions (e.g., the wall). Low-CRS heads provide an optional denoising signal for suppressing such regions when it is beneficial. In the default enhancement path, high-CRS heads construct the candidate enhancement mask; the low-CRS denoising mask can be enabled as a conservative variant.

\noindent\textbf{Attention Mask Construction.}
To decide which image tokens to enhance, we construct token-level attention score maps from CRS-ranked heads. We rank all layer-head pairs by their CRS scores and select the top-$K_h$ and bottom-$K_h$ pairs. For the $l$-th layer, let $\mathcal{H}^{(l)}=\{1,\ldots,H\}$ denote all heads in this layer, and let $\mathcal{H}_{+}^{(l)}(K_h)$ and $\mathcal{H}_{-}^{(l)}(K_h)$ denote the selected high-CRS and low-CRS heads in this layer, respectively. Given the count-relevant token $c$, let $A^{(l,h)}_{c}$ denote its text-to-image attention map in the $h$-th head. For $\sigma\in\{+,-\}$, we average the attention maps within $\mathcal{H}_{\sigma}^{(l)}(K_h)$ to obtain:
\begin{equation}
    S^{(l)}_{\sigma}
    =
    \frac{1}{|\mathcal{H}_{\sigma}^{(l)}(K_h)|}
    \sum_{h\in\mathcal{H}_{\sigma}^{(l)}(K_h)}
    A^{(l,h)}_{c}.
\end{equation}

Here, $S^{(l)}_{+}$ highlights image tokens supported by counting-sensitive heads, while $S^{(l)}_{-}$ captures low-sensitivity activations for optional denoising. We retain the top $\lceil \rho N_I\rceil$ image tokens in each score map, where $N_I$ is the number of image tokens and $\rho$ controls the selected-token ratio, producing binary masks $M^{(l)}_{+}$ and $M^{(l)}_{-}$. With a switch $\lambda_d\in\{0,1\}$, the final enhancement mask is:
\begin{equation}
    M^{(l)}(j)
    =
    M^{(l)}_{+}(j)
    \left(1-\lambda_d M^{(l)}_{-}(j)\right).
\end{equation}
When $\lambda_d=0$, CSVE uses high-CRS enhancement only; when $\lambda_d=1$, tokens selected by low-sensitivity heads are removed by the denoising mask.

\noindent\textbf{Counting-Sensitive Visual Enhancement.}
After obtaining the enhancement mask, we apply a training-free attention modulation during inference. Let $Z^{(l,h)}_{c}$ denote the pre-softmax text-to-image attention logits of the count-relevant token $c$ in the $h$-th head of the $l$-th layer. For the selected layers and the count-relevant token, we use the binary enhancement mask to modulate the visual-token logits:
\begin{equation}
    \widetilde{Z}^{(l,h)}_{c}
    =
    Z^{(l,h)}_{c}
    +
    \beta
    \left(
    M^{(l)}\odot \left|Z^{(l,h)}_{c}\right|
    \right),
\end{equation}
where $\odot$ denotes element-wise multiplication, $\left|\cdot\right|$ converts selected logits into a non-negative boost, and $\beta$ controls the enhancement strength. The attention distribution is then recomputed by softmax:
\begin{equation}
    \widetilde{A}^{(l,h)}_{c,\cdot}
    =
    \mathrm{softmax}
    \left(
    \widetilde{Z}^{(l,h)}_{c}
    \right).
\end{equation}
In this way, CSVE increases the pre-softmax attention scores of selected image tokens for all heads in the same selected layer, enhancing attention to count-relevant image regions during inference without additional training.

\section{Experiments}

\noindent\textbf{LVLMs and Benchmarks.}
We evaluate CSVE on LLaVA-1.5-7B \citep{Liu_2024_CVPR}, InstructBLIP-7B \citep{dai2023instructblip}, InternVL2.5-8B \citep{chen2024internvl}, and ShareGPT4V-7B \citep{chen2024sharegpt4v}, covering projector-based, Q-Former-based, and high-capacity LVLMs. We evaluate on standard counting benchmarks: TallyQA \citep{acharya2019tallyqa}, HowMany-QA \citep{trott2018interpretablecounting}, and a VQAv2-counting subset from VQA v2 \citep{goyal2017making}. More details on models and datasets are provided in Section~B of the supplementary material.

\noindent\textbf{Baselines and Experimental Settings.}
We compare Vanilla inference, VCD \citep{leng2024vcd}, ICD \citep{wang2024icd}, and CSVE under the same single-pass inference setting, while counting-specific methods are discussed separately. For CRS calibration, we select representative CountBench samples \citep{paiss2023countclip} to compute CRS scores and head rankings. We use ``many'' in ``how many'' as the count-relevant token, and associate the following noun with target objects. SAM-derived instance masks are used only for CRS computation, not for test-time inference. For configuration selection, we partition HowMany-QA into disjoint validation and test sets. The validation set is used to select the best configuration for each LVLM, while the test set is used for the final evaluation of method performance. For each model-benchmark pair, all methods use the same prompt format, decoding configuration, and parser. We use deterministic greedy decoding and report exact-match counting accuracy.


\subsection{Main Results}

\begin{table}[t]
\centering
\small
\setlength{\tabcolsep}{7.0pt}
\begin{tabular}{l|cc|cc}
\hline
\multirow[c]{2}{*}{\textbf{Model}} & \multicolumn{2}{c|}{\textbf{Complex Counting}} & \multicolumn{2}{c}{\textbf{General VQA}} \\
\cline{2-5}
 & \textbf{Vanilla} & \textbf{Ours} & \textbf{Vanilla} & \textbf{Ours} \\
\hline
LLaVA-1.5-7B & 32.35 & \textbf{32.71} & 17.10 & \textbf{18.20} \\
InstructBLIP-7B & 46.31 & \textbf{46.83} & 51.50 & \textbf{51.60} \\
InternVL2.5-8B & 55.75 & \textbf{56.83} & 64.70 & \textbf{65.00} \\
ShareGPT4V-7B & 44.20 & \textbf{44.65} & 10.20 & \textbf{12.20} \\
\hline
\end{tabular}
\caption{Verifying the generalization of CSVE to complex counting and general VQA.}
\label{tab:complex_noncount_control}
\end{table}

\noindent\textbf{Performance on Counting Benchmarks.}
Results in Table~\ref{tab:main_counting_results} report the main comparison across all evaluated LVLMs and counting benchmarks, with relative accuracy improvements over the vanilla baseline ranging from 0.87\% to 4.48\%. The largest relative gain appears on LLaVA-1.5-7B for TallyQA, while the smallest appears on ShareGPT4V-7B for VQAv2-counting. These results demonstrate that CSVE achieves consistent performance gains across LVLM architectures and counting datasets.


\noindent\textbf{Comparison with Object-Centric and Counting-Specific Methods.}
We first compare with representative object-centric methods under the matched protocol. VCD and ICD are general hallucination-mitigation methods that adjust visual evidence during decoding; VCD often falls below vanilla and ICD shows mixed behavior, while CSVE remains stronger in most settings. We then consider counting-specific methods, which use given-count verification or count-conflicting prompts and therefore follow a different inference setting from direct counting QA. To account for this line of work, we evaluate a PIH transfer baseline \citep{rudman2026promptinduced} and compare with the LVLM-COUNT pipeline \citep{qharabagh2024lvlmcount}. LVLM-COUNT combines grounding, segmentation, object-aware image division, and multiple counting generations, whereas CSVE applies CRS-guided attention-mask modulation during one direct LVLM generation. Table~\ref{tab:counting_specific_baselines} summarizes their exact-match accuracy and runtime-call requirements on LLaVA-1.5-7B. PIH shows limited transfer to direct counting QA, while LVLM-COUNT obtains higher observed accuracy with more runtime calls; CSVE provides a single-pass alternative with fewer calls. Detailed wall-clock comparisons are provided in Section~F of the supplementary material.

\noindent\textbf{Reliability Verification.}
We further examine whether the gains are reliable using paired bootstrap confidence intervals. For each model-benchmark pair, we resample test examples with replacement while keeping vanilla and CSVE predictions paired. We then compute the accuracy gain over vanilla and take the central 95\% range as $\Delta$ CI. When $0\notin\Delta\mathrm{CI}$, the improvement is reliable. The results show that most CSVE intervals are above zero, indicating reliable improvements across most LVLM architectures and datasets.

\noindent\textbf{Generalization to Complex Counting and General VQA.}
As shown in Table~\ref{tab:complex_noncount_control}, CSVE consistently improves over the vanilla baseline across all LVLMs on Complex Counting, which uses the TallyQA-Complex split. We also evaluate a non-counting VQAv2 control subset. Under this evaluated control protocol, CSVE does not show degradation in the reported normalized text exact-match accuracy. More results are provided in Section~D of the supplementary material.

\subsection{Ablation and Further Analysis}

\noindent\textbf{Effect of CRS-based Head Selection.}
We further examine the role of the high-CRS head set $\mathcal{H}_{+}^{(l)}(K_h)$ in localizing counting-sensitive evidence for CSVE, and separately study the enhancement scope. Table~\ref{tab:csve_component_ablation} shows that high-CRS heads improve over vanilla, whereas random heads drop below vanilla. Vanilla-attention boosting and random-token boosting remain below CSVE, which supports the value of CRS-based localization over arbitrary visual-token enhancement. These results indicate that CRS-based selection provides a reliable localization signal for counting-sensitive evidence, and CSVE uses this signal to guide layer-wide enhancement in the selected layer. More results are provided in Section~F of the supplementary material.


\noindent\textbf{Exploring the Selection of Enhancement Configurations.}
We then examine the head budget $K_h$, token ratio $\rho$, and enhancement strength $\beta$ using representative configurations from the same setting. Table~\ref{tab:csve_hyperparam_sensitivity} shows that the best observed result uses $K_h=100$, $\beta=2.0$, and $\rho=0.15$. Beyond this best setting, all tested configurations remain above the vanilla baseline, validating the effectiveness of CSVE across different choices of $K_h$, $\beta$, and $\rho$.

\begin{table}[t]
\centering
\begin{minipage}[t]{0.49\linewidth}
\centering
\small
\setlength{\tabcolsep}{7.0pt}
\begin{tabular}{lc}
\hline
\textbf{Variant} & \textbf{Acc.} \\
\hline
Vanilla Inference & 40.11 \\
High-CRS Head  & \textbf{40.80} \\
Random-Head  & 39.60 \\
Vanilla-Attention  & 39.71 \\
Random-Token  & 40.36 \\
\hline
\end{tabular}
\caption{Effect of CRS-based Head Selection.}
\label{tab:csve_component_ablation}
\end{minipage}
\hfill
\begin{minipage}[t]{0.49\linewidth}
\centering
\small
\setlength{\tabcolsep}{6.0pt}
\begin{tabular}{cccc}
\hline
\textbf{$K_h$} & \textbf{$\beta$} & \textbf{$\rho$} & \textbf{Acc.} \\
\hline
50 & 1.5 & 0.15 & 40.33 \\
50 & 2.0 & 0.25 & 40.40 \\
100 & 1.5 & 0.15 & 40.53 \\
100 & 2.0 & 0.15 & \textbf{40.80} \\
100 & 2.0 & 0.25 & 40.69 \\
\hline
\end{tabular}
\caption{Effect of CSVE Enhancement Configurations.}
\label{tab:csve_hyperparam_sensitivity}
\end{minipage}
\end{table}

\begin{figure}[t]
\centering
\begin{minipage}{0.49\linewidth}
\centering
\begin{overpic}[width=\linewidth]{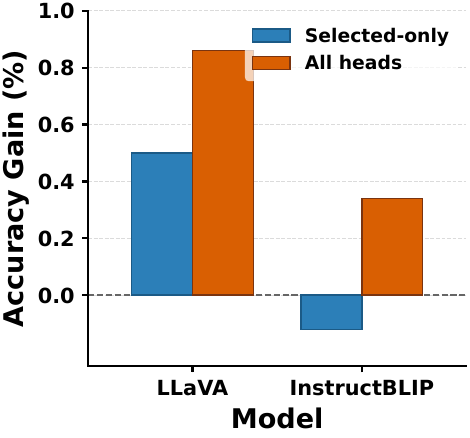}
  \put(-1,99){\makebox(0,0)[lt]{\textbf{(a)}}}
\end{overpic}
\end{minipage}
\hfill
\begin{minipage}{0.49\linewidth}
\centering
\begin{overpic}[width=\linewidth]{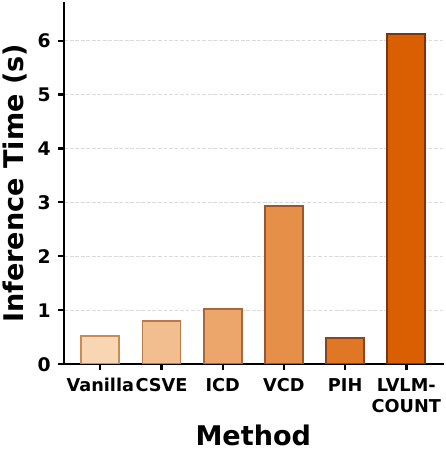}
  \put(-1,99){\makebox(0,0)[lt]{\textbf{(b)}}}
\end{overpic}
\end{minipage}
\caption{(a) Comparison of different enhancement scopes. (b) Inference time across different methods.}
\label{fig:scope_speed_analysis}
\end{figure}

\noindent\textbf{Exploring the Scope of Enhancement.}
We further compare two enhancement scopes: applying the mask $M^{(l)}$ to the selected high-CRS heads $\mathcal{H}_{+}^{(l)}(K_h)$, and applying $M^{(l)}$ to all heads $\mathcal{H}^{(l)}$ in the selected layer. Figure~\ref{fig:scope_speed_analysis}(a) reports representative gains over the corresponding vanilla models for a subset of the tested settings. All-head application is stronger in these representative cases; selected-head-only enhancement yields weaker gains and a slight drop on InstructBLIP-7B. This indicates that high-CRS heads serve to localize counting-sensitive evidence in the selected layers, and the enhancement is most effective when the mask is applied to all heads in the selected layer. The gain comes from CRS-based localization followed by layer-wide enhancement.

\noindent\textbf{Inference Speed.}
Finally, we compare the inference time of our method with that of the baselines in Figure~\ref{fig:scope_speed_analysis}(b). Timing excludes model loading but includes image loading, preprocessing, processor calls, generation, and decoding. VCD and ICD introduce larger overhead due to additional decoding or contrastive computation, while PIH has a similar cost to vanilla inference. LVLM-COUNT incurs the largest overhead because it combines grounding, segmentation, object-aware image division, and multiple counting generations. In contrast, our method adds moderate inference cost because it modifies attention during generation, while remaining faster than ICD, VCD, and LVLM-COUNT under the same timing protocol.

\section{Conclusion}
In this paper, we propose a training-free framework to mitigate numerical hallucinations in LVLMs. We define the Counting-Relevant Sensitive (CRS) score to identify counting-sensitive attention heads, and introduce Counting-Sensitive Visual Enhancement (CSVE) to enhance attention toward count-relevant image regions with an optional low-CRS denoising mask. Experiments across multiple datasets and LVLM architectures show that CSVE brings accuracy improvements, supporting the usefulness of counting-sensitive attention modulation for improving the numerical reliability of LVLMs without training.

\section{Limitations}
Our method focuses on training-free mitigation for visual counting QA. It uses CRS calibration with SAM-derived masks to obtain model-specific head rankings and introduces moderate inference overhead through attention modulation. Although no instance masks or model training are required at test time, future work can reduce calibration cost and extend count-token selection to broader counting questions.

\section*{LLM Usage Statement}
The authors take full responsibility for all submitted content. All large language models used in this paper served solely as auxiliary tools. Specifically, the manuscript in full or in substantial part was submitted to OpenAI (ChatGPT / GPT) solely to obtain reviewer-style feedback. In the areas of writing and text editing (language, restructuring, and drafting of prose), preparation of related work and citations, code and implementation, experiments (design, execution, and analysis of results), figures, diagrams, and visual material, data (synthetic data, dataset construction, and annotation), and research ideas, hypotheses, claims, or conclusions, large language models or AI tools were used solely as auxiliary instruments to edit, polish, or provide referential feedback on author-produced content, and did not substitute for the authors’ substantive research and creative work. The authors independently checked and verified all content and bear full responsibility for the final manuscript.
{
    \small
    \bibliographystyle{ieeenat_fullname}
    \bibliography{main}

@String(CVPR= {IEEE Conf. Comput. Vis. Pattern Recog.})

@String(AAAI = {AAAI})

@String(CVPR  = {CVPR})

@InProceedings{Liu_2024_CVPR,
    author    = {Liu, Haotian and Li, Chunyuan and Li, Yuheng and Lee, Yong Jae},
    title     = {Improved Baselines with Visual Instruction Tuning},
    booktitle = {Proceedings of the IEEE/CVF Conference on Computer Vision and Pattern Recognition (CVPR)},
    month     = {June},
    year      = {2024},
    pages     = {26296-26306}
}

@article{dai2023instructblip,
  title={Instructblip: Towards general-purpose vision-language models with instruction tuning},
  author={Dai, Wenliang and Li, Junnan and Li, Dongxu and Tiong, Anthony and Zhao, Junqi and Wang, Weisheng and Li, Boyang and Fung, Pascale N and Hoi, Steven},
  journal={Advances in neural information processing systems},
  volume={36},
  pages={49250--49267},
  year={2023}
}

@inproceedings{chen2024sharegpt4v,
  title={Sharegpt4v: Improving large multi-modal models with better captions},
  author={Chen, Lin and Li, Jinsong and Dong, Xiaoyi and Zhang, Pan and He, Conghui and Wang, Jiaqi and Zhao, Feng and Lin, Dahua},
  booktitle={European Conference on Computer Vision},
  pages={370--387},
  year={2024},
  organization={Springer}
}

@inproceedings{chen2024internvl,
  title={Intern VL: Scaling up Vision Foundation Models and Aligning for Generic Visual-Linguistic Tasks},
  author={Chen, Zhe and Wu, Jiannan and Wang, Wenhai and Su, Weijie and Chen, Guo and Xing, Sen and Zhong, Muyan and Zhang, Qinglong and Zhu, Xizhou and Lu, Lewei and others},
  booktitle={2024 IEEE/CVF Conference on Computer Vision and Pattern Recognition (CVPR)},
  pages={24185--24198},
  year={2024},
  organization={IEEE Computer Society}
}

@inproceedings{acharya2019tallyqa,
  title={Tallyqa: Answering complex counting questions},
  author={Acharya, Manoj and Kafle, Kushal and Kanan, Christopher},
  booktitle={Proceedings of the AAAI conference on artificial intelligence},
  volume={33},
  number={01},
  pages={8076--8084},
  year={2019}
}

@inproceedings{trott2018interpretablecounting,
  title={Interpretable Counting for Visual Question Answering},
  author={Trott, Alexander and Xiong, Caiming and Socher, Richard},
  booktitle={International Conference on Learning Representations},
  year={2018}
}

@inproceedings{goyal2017making,
  title={Making the v in vqa matter: Elevating the role of image understanding in visual question answering},
  author={Goyal, Yash and Khot, Tejas and Summers-Stay, Douglas and Batra, Dhruv and Parikh, Devi},
  booktitle={Proceedings of the IEEE conference on computer vision and pattern recognition},
  pages={6904--6913},
  year={2017}
}

@inproceedings{leng2024vcd,
  title={Mitigating object hallucinations in large vision-language models through visual contrastive decoding},
  author={Leng, Sicong and Zhang, Hang and Chen, Guanzheng and Li, Xin and Lu, Shijian and Miao, Chunyan and Bing, Lidong},
  booktitle={Proceedings of the IEEE/CVF Conference on Computer Vision and Pattern Recognition},
  pages={13872--13882},
  year={2024}
}

@inproceedings{chen2024halc,
  title={HALC: object hallucination reduction via adaptive focal-contrast decoding},
  author={Chen, Zhaorun and Zhao, Zhuokai and Luo, Hongyin and Yao, Huaxiu and Li, Bo and Zhou, Jiawei},
  booktitle={Proceedings of the 41st International Conference on Machine Learning},
  pages={7824--7846},
  year={2024}
}

@inproceedings{jiang2025attentionlens,
  title={Devils in middle layers of large vision-language models: Interpreting, detecting and mitigating object hallucinations via attention lens},
  author={Jiang, Zhangqi and Chen, Junkai and Zhu, Beier and Luo, Tingjin and Shen, Yankun and Yang, Xu},
  booktitle={Proceedings of the IEEE/CVF Conference on Computer Vision and Pattern Recognition},
  pages={25004--25014},
  year={2025}
}

@inproceedings{xie2024vdpo,
  title={V-dpo: Mitigating hallucination in large vision language models via vision-guided direct preference optimization},
  author={Xie, Yuxi and Li, Guanzhen and Xu, Xiao and Kan, Min-Yen},
  booktitle={Findings of the Association for Computational Linguistics: EMNLP 2024},
  pages={13258--13273},
  year={2024}
}

@inproceedings{wu2025ecmPO,
  title={Mitigating hallucinations in large vision-language models via entity-centric multimodal preference optimization},
  author={Wu, Jiulong and Shi, Zhengliang and Wang, Shuaiqiang and Huang, Jizhou and Yin, Dawei and Yan, Lingyong and Cao, Min and Zhang, Min},
  booktitle={Proceedings of the 2025 Conference on Empirical Methods in Natural Language Processing},
  pages={19456--19472},
  year={2025}
}

@inproceedings{zhang2025mllmsknow,
  title={Mllms know where to look: Training-free perception of small visual details with multimodal llms},
  author={Khayatkhoei, Mahyar and Chhikara, Prateek and Ilievski, Filip and others},
  booktitle={International Conference on Learning Representations},
  volume={2025},
  pages={68194--68213},
  year={2025}
}

@inproceedings{tong2024eyes,
  title={Eyes wide shut? exploring the visual shortcomings of multimodal llms},
  author={Tong, Shengbang and Liu, Zhuang and Zhai, Yuexiang and Ma, Yi and LeCun, Yann and Xie, Saining},
  booktitle={Proceedings of the IEEE/CVF conference on computer vision and pattern recognition},
  pages={9568--9578},
  year={2024}
}

@inproceedings{guan2024hallusionbench,
  title={Hallusionbench: An Advanced Diagnostic Suite for Entangled Language Hallucination and Visual Illusion in Large Vision-Language Models},
  author={Guan, Tianrui and Liu, Fuxiao and Wu, Xiyang and Xian, Ruiqi and Li, Zongxia and Liu, Xiaoyu and Wang, Xijun and Chen, Lichang and Huang, Furong and Yacoob, Yaser and others},
  booktitle={2024 IEEE/CVF Conference on Computer Vision and Pattern Recognition (CVPR)},
  pages={14375--14385},
  year={2024},
  organization={IEEE}
}

@inproceedings{bi2025unveiling,
  title={Unveiling visual perception in language models: An attention head analysis approach},
  author={Bi, Jing and Guo, Junjia and Tang, Yunlong and Wen, Lianggong Bruce and Liu, Zhang and Wang, Bingjie and Xu, Chenliang},
  booktitle={Proceedings of the Computer Vision and Pattern Recognition Conference},
  pages={4135--4144},
  year={2025}
}

@inproceedings{kang2025fewheads,
  title={Your large vision-language model only needs a few attention heads for visual grounding},
  author={Kang, Seil and Kim, Jinyeong and Kim, Junhyeok and Hwang, Seong Jae},
  booktitle={Proceedings of the Computer Vision and Pattern Recognition Conference},
  pages={9339--9350},
  year={2025}
}

@inproceedings{elhelo2024maps,
  title={Inferring functionality of attention heads from their parameters},
  author={Elhelo, Amit and Geva, Mor},
  booktitle={Proceedings of the 63rd Annual Meeting of the Association for Computational Linguistics (Volume 1: Long Papers)},
  pages={17701--17733},
  year={2025}
}

@inproceedings{xiao2024duoattention,
title={DuoAttention: Efficient Long-Context {LLM} Inference with Retrieval and Streaming Heads},
author={Guangxuan Xiao and Jiaming Tang and Jingwei Zuo and junxian guo and Shang Yang and Haotian Tang and Yao Fu and Song Han},
booktitle={The Thirteenth International Conference on Learning Representations},
year={2025},
url={https://openreview.net/forum?id=cFu7ze7xUm}
}

@misc{zhang2024quantity,
      title={Quantity Matters: Towards Assessing and Mitigating Number Hallucination in Large Vision-Language Models}, 
      author={Huixuan Zhang and Junzhe Zhang and Xiaojun Wan},
      year={2024},
      eprint={2403.01373},
      archivePrefix={arXiv},
      primaryClass={cs.CL},
      url={https://arxiv.org/abs/2403.01373}, 
}

@inproceedings{paiss2023countclip,
  title={Teaching clip to count to ten},
  author={Paiss, Roni and Ephrat, Ariel and Tov, Omer and Zada, Shiran and Mosseri, Inbar and Irani, Michal and Dekel, Tali},
  booktitle={Proceedings of the IEEE/CVF international conference on computer vision},
  pages={3170--3180},
  year={2023}
}

@misc{qharabagh2024lvlmcount,
      title={LVLM-COUNT: Enhancing the Counting Ability of Large Vision-Language Models}, 
      author={Muhammad Fetrat Qharabagh and Mohammadreza Ghofrani and Kimon Fountoulakis},
      year={2026},
      eprint={2412.00686},
      archivePrefix={arXiv},
      primaryClass={cs.CV},
      url={https://arxiv.org/abs/2412.00686}, 
}

@misc{rudman2026promptinduced,
      title={Mechanisms of Prompt-Induced Hallucination in Vision-Language Models}, 
      author={William Rudman and Michal Golovanevsky and Dana Arad and Yonatan Belinkov and Ritambhara Singh and Carsten Eickhoff and Kyle Mahowald},
      year={2026},
      eprint={2601.05201},
      archivePrefix={arXiv},
      primaryClass={cs.CV},
      url={https://arxiv.org/abs/2601.05201}, 
}

@inproceedings{nguyen2025pairtally,
  title={Can Current AI Models Count What We Mean, Not What They See? A Benchmark and Systematic Evaluation},
  author={Nguyen, Gia Khanh and Huang, Yifeng and Hoai, Minh},
  booktitle={2025 International Conference on Digital Image Computing: Techniques and Applications (DICTA)},
  pages={1--8},
  year={2025},
  organization={IEEE}
}

@inproceedings{wang2024icd,
  title={Mitigating hallucinations in large vision-language models with instruction contrastive decoding},
  author={Wang, Xintong and Pan, Jingheng and Ding, Liang and Biemann, Chris},
  booktitle={Findings of the Association for Computational Linguistics: ACL 2024},
  pages={15840--15853},
  year={2024}
}

@inproceedings{kirillov2023segment,
  title={Segment anything},
  author={Kirillov, Alexander and Mintun, Eric and Ravi, Nikhila and Mao, Hanzi and Rolland, Chloe and Gustafson, Laura and Xiao, Tete and Whitehead, Spencer and Berg, Alexander C and Lo, Wan-Yen and others},
  booktitle={Proceedings of the IEEE/CVF international conference on computer vision},
  pages={4015--4026},
  year={2023}
}

@misc{bai2025qwen3vltechnicalreport,
      title={Qwen3-VL Technical Report}, 
      author={Shuai Bai and Yuxuan Cai and Ruizhe Chen and Keqin Chen and Xionghui Chen and Zesen Cheng and Lianghao Deng and Wei Ding and Chang Gao and Chunjiang Ge and Wenbin Ge and Zhifang Guo and Qidong Huang and Jie Huang and Fei Huang and Binyuan Hui and Shutong Jiang and Zhaohai Li and Mingsheng Li and Mei Li and Kaixin Li and Zicheng Lin and Junyang Lin and Xuejing Liu and Jiawei Liu and Chenglong Liu and Yang Liu and Dayiheng Liu and Shixuan Liu and Dunjie Lu and Ruilin Luo and Chenxu Lv and Rui Men and Lingchen Meng and Xuancheng Ren and Xingzhang Ren and Sibo Song and Yuchong Sun and Jun Tang and Jianhong Tu and Jianqiang Wan and Peng Wang and Pengfei Wang and Qiuyue Wang and Yuxuan Wang and Tianbao Xie and Yiheng Xu and Haiyang Xu and Jin Xu and Zhibo Yang and Mingkun Yang and Jianxin Yang and An Yang and Bowen Yu and Fei Zhang and Hang Zhang and Xi Zhang and Bo Zheng and Humen Zhong and Jingren Zhou and Fan Zhou and Jing Zhou and Yuanzhi Zhu and Ke Zhu},
      year={2025},
      eprint={2511.21631},
      archivePrefix={arXiv},
      primaryClass={cs.CV},
      url={https://arxiv.org/abs/2511.21631}, 
}
}

\clearpage
\setcounter{page}{1}
\maketitlesupplementary
\appendix
\section{Implementation Details}
\label{app:implementation_details}

\subsection{SAM-Assisted Mask Annotation}
\begin{figure*}[t]
\centering
\includegraphics[width=\textwidth]{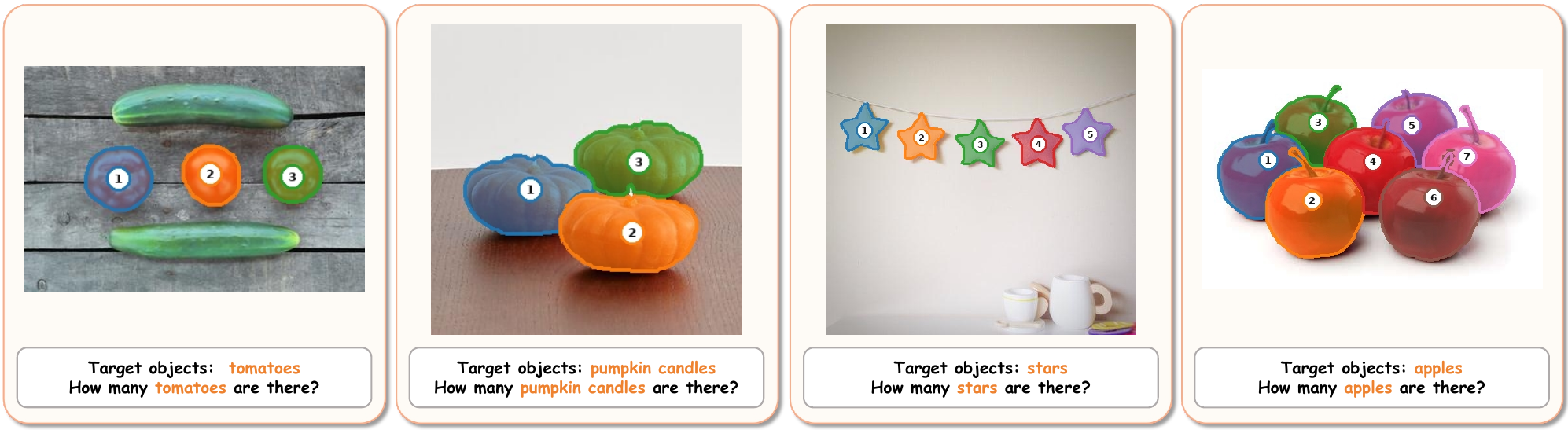}
\caption{SAM-assisted annotation standard for CRS calibration. In each example, the counting question determines the target objects, and the colored numbered masks show the annotated count-relevant object instances used for offline CRS computation.}
\label{fig:app_sam_annotation_examples}
\end{figure*}

The CRS calibration stage requires instance masks for count-relevant objects. These masks are used only offline and are never required during test-time inference. For each calibration image-question pair, we first identify the object category associated with the counting question. We manually annotate the masks corresponding to count-relevant object instances using SAM \citep{kirillov2023segment}. The instance masks are retained separately for computing the CRS score. Figure~\ref{fig:app_sam_annotation_examples} shows the annotation standard used in CRS calibration. The counting question first determines which object category should be counted, and the SAM annotation is then applied only to instances from that category. For example, for the question ``How many tomatoes are there?'', the queried objects are tomatoes. We therefore annotate the three tomato instances in the image and compute CRS over their individual masks. These masks provide the visual evidence for CRS computation because they cover the objects that directly determine the answer to the counting question.

\subsection{CRS Calibration and Head Ranking}
We construct a small CRS calibration set from CountBench \citep{paiss2023countclip} by selecting 10 samples for each object count from 2 to 10. For questions following the common ``how many'' form, the count-relevant token is ``many'', and the following noun is used to associate the question with target object instances. For each model, we collect the text-to-image attention maps of the count-relevant token, compute the area-normalized concentration on each annotated instance mask, and average the resulting ratios as defined in the main paper. For InstructBLIP, we obtain patch-level maps by composing attention from language tokens to image queries with Q-Former cross-attention averaged over Q-Former heads. This produces a model-specific ranking of layer-head pairs. The globally top-$K_h$ and bottom-$K_h$ layer-head pairs induce the per-layer high-CRS sets $\mathcal{H}_{+}^{(l)}(K_h)$ and low-CRS sets $\mathcal{H}_{-}^{(l)}(K_h)$, respectively.

\subsection{Attention Modulation}

At inference time, CSVE does not use SAM masks or additional model training. The offline CRS ranking determines the selected heads. These heads construct the enhancement mask $M^{(l)}$ from the count-relevant token $c$ in the current image-question attention map. The optional low-CRS filtering signal is incorporated into $M^{(l)}$ when enabled. The resulting mask is applied to the pre-softmax text-to-image attention scores of all heads $\mathcal{H}^{(l)}$ in the same selected layer, after which softmax is computed over the complete causal attention row. The intervention is active during both prompt prefill and autoregressive decoding; each decoding step modulates the current query row while leaving cached prompt rows unchanged. For InstructBLIP, this modulation is applied to its autoregressive language decoder, while the Q-Former remains unchanged. Unless otherwise specified, all reported results use greedy decoding and apply CSVE during inference, with model-specific values of $K_h$, $\beta$, and $\rho$.

\section{Models and Benchmarks}
\label{app:models_and_benchmarks}

\subsection{Evaluated LVLMs}
We evaluate four LVLMs with different architectural designs: LLaVA-1.5-7B \citep{Liu_2024_CVPR}, InstructBLIP-7B \citep{dai2023instructblip}, InternVL2.5-8B \citep{chen2024internvl}, and ShareGPT4V-7B \citep{chen2024sharegpt4v}. As shown in Table~\ref{tab:app_model_architecture}, these models differ in visual encoders, vision-language alignment modules, and language backbones. These differences allow us to examine whether CSVE transfers across LVLM architectures rather than relying on a model-specific attention pattern. For each model, the direct-generation comparisons use the same model weights, image preprocessing, prompt format, decoding configuration, and answer parser.

\subsection{Counting Benchmarks}
We evaluate on three standard counting benchmarks. TallyQA \citep{acharya2019tallyqa} contains simple and complex counting questions, where complex questions require more compositional reasoning over the image. HowMany-QA \citep{trott2018interpretablecounting} focuses on open-ended visual counting questions from natural images. VQAv2-counting is a subset of VQA v2 \citep{goyal2017making} whose questions target numeric counts. We report exact-match counting accuracy, where the extracted number must match the ground-truth count.

\begin{table}[t]
\centering
\small
\renewcommand{\arraystretch}{1.05}
\setlength{\tabcolsep}{9.5pt}
\begin{tabular}{lccc}
\hline\hline
\textbf{Benchmark} & \textbf{Vanilla} & \textbf{PIH Method} & \textbf{Ours} \\
\hline
HowMany-QA & 40.11 & 38.89 & \textbf{40.80} \\
TallyQA & 41.28 & 40.37 & \textbf{43.13} \\
VQAv2-counting & 39.20 & 38.69 & \textbf{39.98} \\
\hline\hline
\end{tabular}
\caption{PIH transfer baseline on LLaVA-1.5-7B. The PIH method shows limited transfer to direct counting QA in this setting.}
\label{tab:app_pih_transfer_baseline}
\end{table}

\subsection{Prompting and Answer Normalization}
The direct-generation methods are evaluated under a single-pass counting QA setting, while LVLM-COUNT follows its separate multi-stage pipeline. For the direct-generation methods, we use deterministic greedy decoding with the same maximum generation length within each model-benchmark pair. For counting questions, the answer parser extracts a valid numeric answer from the generated response, including common written number words, and a prediction is counted as correct only when the parsed number exactly matches the ground-truth count. For the non-counting VQAv2 control, we use normalized text exact-match accuracy by comparing normalized generated and reference text without applying the numeric parser. Samples without a valid match under the corresponding protocol are treated as incorrect.

\subsection{Randomness and Seeds}
All main accuracy experiments use deterministic greedy decoding, so stochastic sampling does not affect the reported model outputs. For bootstrap confidence intervals, we use 10,000 resamples with seed 20260723. Random-token boosting uses seed 20260726. The non-counting VQAv2 control subset is sampled with seed 20260723.

\section{PIH Transfer Baseline}
\label{app:pih_transfer_baseline}

Counting-specific methods often use given-count verification, query decomposition, or auxiliary count-conflicting prompts. PIH \citep{rudman2026promptinduced} studies prompt-induced counting hallucinations by constructing count-conflicting prompts and identifying attention heads whose ablation reduces hallucinated responses under this conflict-based setting. Thus, PIH mainly addresses hallucinations triggered by auxiliary textual conflicts, while our setting requires direct count generation from the original image and question without auxiliary prompts or verification. To include this line of work, we evaluate a PIH transfer baseline on LLaVA-1.5-7B while keeping the same images, questions, decoding setting, and answer parser as our evaluation. As shown in Table~\ref{tab:app_pih_transfer_baseline}, PIH falls below vanilla on all three benchmarks, indicating limited compatibility with direct counting QA, whereas CSVE improves over vanilla in the same inference setting.

\begin{table}[t]
\centering
\small
\setlength{\tabcolsep}{6.5pt}
\begin{tabular}{l|cc|cc}
\hline
\multirow[c]{2}{*}{\textbf{Model}} & \multicolumn{2}{c|}{\textbf{Complex Counting}} & \multicolumn{2}{c}{\shortstack{\textbf{Normalized Text}\\\textbf{Exact}}} \\
\cline{2-5}
 & \textbf{Vanilla} & \textbf{Ours} & \textbf{Vanilla} & \textbf{Ours} \\
\hline
LLaVA-1.5-7B & 32.35 & \textbf{32.71} & 17.10 & \textbf{18.20} \\
InstructBLIP-7B & 46.31 & \textbf{46.83} & 51.50 & \textbf{51.60} \\
InternVL2.5-8B & 55.75 & \textbf{56.83} & 64.70 & \textbf{65.00} \\
ShareGPT4V-7B & 44.20 & \textbf{44.65} & 10.20 & \textbf{12.20} \\
\hline
\end{tabular}
\caption{Complex counting and general VQA controls. Complex Counting uses the TallyQA-Complex split. General VQA uses a non-counting VQAv2 subset and normalized text exact-match accuracy.}
\label{tab:app_complex_general_vqa}
\end{table}

\section{Complex Counting and General VQA Controls}
\label{app:complex_general_vqa}

We construct two complementary control tasks: Complex Counting and General VQA. Complex Counting uses the TallyQA-Complex split, whose questions usually require more compositional reasoning over object categories, attributes, or spatial relations than simple counting questions. General VQA is constructed from VQAv2 by removing questions that ask for counts, such as ``how many'' questions and other obvious counting-question patterns. For questions without a literal ``many'' token, the control configuration retains each model's offline CRS-ranked heads and constructs the visual mask from each available text-query row. As shown in Table~\ref{tab:app_complex_general_vqa}, we compare vanilla inference with CSVE on both tasks. CSVE remains effective on harder counting questions and does not show degradation in normalized text exact-match accuracy under the evaluated general VQA control protocol.

\begin{table}[t]
\centering
\small
\setlength{\tabcolsep}{17.0pt}
\begin{tabular}{lcc}
\hline\hline
\textbf{Variant} & \textbf{Exact} & \textbf{VQA} \\
\hline
Vanilla & 40.11 & 51.67 \\
High-CRS heads & \textbf{40.80} & \textbf{52.27} \\
Random heads & 39.60 & 51.28 \\
Vanilla-attention boosting & 39.71 & 51.27 \\
Random-token boosting & 40.36 & 51.70 \\
\hline\hline
\end{tabular}
\caption{Component and token-selection controls on LLaVA-1.5-7B and HowMany-QA.}
\label{tab:app_component_controls}
\end{table}

\section{Detailed Counting Results}
\label{app:detailed_counting_results}


Table~\ref{tab:app_detailed_counting_results} provides the detailed version of the main comparison by separating TallyQA into simple and complex splits. This split-level view shows that the gain is not limited to simple counting questions. On TallyQA-Simple, CSVE improves over vanilla for all evaluated LVLMs, with relative accuracy improvements ranging from 0.73\% on InternVL2.5-8B to 6.02\% on LLaVA-1.5-7B. On TallyQA-Complex, CSVE also improves all four models, with relative accuracy improvements ranging from 1.02\% on ShareGPT4V-7B to 1.94\% on InternVL2.5-8B. 

\section{Additional Ablations and Controls}
\label{app:additional_ablations}

We provide additional results for the component analysis and inference speed. Unless otherwise specified, these ablations use LLaVA-1.5-7B on HowMany-QA with the same decoding and parsing protocol as the main experiments.

\subsection{Component Controls}
To examine whether the gain comes from CRS-based head selection and visual-token selection, we design several component controls under the same LLaVA-1.5-7B and HowMany-QA setting. Vanilla denotes standard greedy decoding without attention modulation. High-CRS heads correspond to the default CSVE setting, where the enhancement mask $M^{(l)}$ is constructed from heads in the selected high-CRS set $\mathcal{H}_{+}^{(l)}(K_h)$ and then applied to all heads in the selected layer. Random heads keep the same number of selected heads but replace the high-CRS ranking with randomly sampled heads, which tests whether the gain simply comes from modifying attention heads. Vanilla-attention boosting removes CRS-based head selection and directly boosts visual attention according to the original attention distribution. Random-token boosting keeps the boosting strength and token ratio comparable to CSVE but applies the enhancement to randomly selected visual tokens. As shown in Table~\ref{tab:app_component_controls}, high-CRS heads outperform vanilla and all control variants, while random heads, vanilla-attention boosting, and random-token boosting remain below CSVE. These results show that arbitrary head selection, generic attention boosting, and random visual-token enhancement are not sufficient to match CSVE, supporting the role of CRS-selected counting-sensitive heads.

\begin{table}[t]
\centering
\small
\setlength{\tabcolsep}{4.0pt}
\begin{tabular}{lccc}
\hline\hline
\textbf{Method} & \textbf{$n$} & \textbf{Sec./Sample} & \textbf{Increase vs. Vanilla} \\
\hline
Vanilla & 200 & 0.5156 & -- \\
CSVE & 200 & 0.8039 & +55.93\% \\
ICD & 200 & 1.0250 & +98.80\% \\
VCD & 200 & 2.9299 & +468.25\% \\
PIH & 200 & 0.4816 & -6.59\% \\
LVLM-COUNT$^{\dagger}$ & 200 & 6.1318 & +1089.10\% \\
\hline\hline
\end{tabular}
\caption{Inference-time comparison on LLaVA-1.5-7B and HowMany-QA. Timing uses 200 samples, five warmup examples, greedy decoding, and batch size 1. The increase is computed relative to vanilla inference.}
\label{tab:app_inference_speed}
\end{table}

\subsection{Inference Speed}
To examine the inference cost of our method, we measure wall-clock inference time on LLaVA-1.5-7B and HowMany-QA under the same greedy decoding setting. The comparison includes vanilla inference, PIH, CSVE, ICD, VCD, and LVLM-COUNT, with 200 test samples and five warmup examples. Timing excludes model loading but includes image loading, preprocessing, processor calls, generation, and decoding. Each entry reports the mean over one pass through the 200 timed samples. As shown in Table~\ref{tab:app_inference_speed}, CSVE increases the per-sample inference time by 55.93\% relative to the original model, while remaining faster than ICD, VCD, and LVLM-COUNT under the same protocol.

\begin{table*}[t]
\centering
\small
\setlength{\tabcolsep}{17.5pt}
\begin{tabular}{llll}
\hline\hline
\textbf{Model} & \textbf{Visual Encoder} & \textbf{Language Backbone} & \textbf{Connection} \\
\hline
LLaVA-1.5-7B & CLIP ViT-L/14-336 & Vicuna-v1.5-7B & MLP projector \\
InstructBLIP-7B & EVA-CLIP ViT-G/14 & Vicuna-v1.5-7B & Q-Former \\
InternVL2.5-8B & InternViT-300M-V2.5 & InternLM2.5-7B & MLP projector \\
ShareGPT4V-7B & CLIP ViT-L/14-336 & Vicuna-v1.5-7B & MLP projector \\
\hline\hline
\end{tabular}
\caption{Architectural overview of the LVLMs evaluated in the main paper.}
\label{tab:app_model_architecture}
\end{table*}

\begin{table*}[t]
\centering
\small
\renewcommand{\arraystretch}{1.05}
\setlength{\tabcolsep}{5.0pt}
\begin{tabular}{l|l|c|c|c|c}
\hline\hline
\textbf{Benchmark} & \textbf{Method} & \textbf{LLaVA-1.5-7B} & \textbf{InstructBLIP-7B} & \textbf{InternVL2.5-8B} & \textbf{ShareGPT4V-7B} \\
\hline
\multirow[c]{4}{*}{\begin{tabular}[c]{@{}l@{}}\textbf{TallyQA} (Simple)\end{tabular}} & Vanilla & 47.34 & 67.59 & 77.62 & 65.52 \\
 & + VCD & 46.16 & 66.63 & 75.58 & 65.60 \\
 & + ICD & 45.17 & 61.12 & 75.06 & \textbf{67.83} \\
 & \textbf{+ Ours} & \textbf{50.19} & \textbf{68.38} & \textbf{78.19} & 67.10 \\
\hline
\multirow[c]{4}{*}{\begin{tabular}[c]{@{}l@{}}\textbf{TallyQA} (Complex)\end{tabular}} & Vanilla & 32.35 & 46.31 & 55.75 & 44.20 \\
 & + VCD & 31.42 & 46.29 & 54.26 & 44.31 \\
 & + ICD & \textbf{34.61} & 39.84 & 53.43 & \textbf{44.94} \\
 & \textbf{+ Ours} & 32.71 & \textbf{46.83} & \textbf{56.83} & 44.65 \\
\hline
\multirow[c]{4}{*}{\textbf{HowMany-QA}} & Vanilla & 40.11 & 53.29 & 55.82 & 48.31 \\
 & + VCD & 36.13 & 48.67 & 53.84 & 47.78 \\
 & + ICD & \textbf{41.04} & 47.78 & 54.09 & 48.24 \\
 & \textbf{+ Ours} & 40.80 & \textbf{53.98} & \textbf{56.80} & \textbf{48.91} \\
\hline
\multirow[c]{4}{*}{\textbf{VQAv2-counting}} & Vanilla & 39.20 & 49.94 & 53.21 & 47.29 \\
 & + VCD & 35.10 & 45.26 & 51.72 & 46.30 \\
 & + ICD & 39.18 & 44.97 & 51.42 & 47.24 \\
 & \textbf{+ Ours} & \textbf{39.98} & \textbf{50.42} & \textbf{53.86} & \textbf{47.70} \\
\hline\hline
\end{tabular}
\caption{Detailed performance comparison with TallyQA simple/complex splits. Boldface denotes the best result within each column and benchmark subset.}
\label{tab:app_detailed_counting_results}
\end{table*}

\end{document}